\documentclass[pdflatex,sn-nature]{sn-jnl}% Style for submissions to Nature Portfolio journals
\usepackage{graphicx}%
\usepackage{multirow}%
\usepackage{amsmath,amssymb,amsfonts}%
\usepackage{amsthm}%
\usepackage{mathrsfs}%
\usepackage[title]{appendix}%
\usepackage{xcolor}%
\definecolor{chgcolor}{rgb}{0.0,0.55,0.15}% changes since paper_old.tex are marked with \chg{...}
\usepackage{textcomp}%
\usepackage{manyfoot}%
\usepackage{booktabs}%
\usepackage{algorithm}%
\usepackage{algorithmicx}%
\usepackage{algpseudocode}%
\usepackage{listings}%
\usepackage{makecell}
\usepackage{threeparttable}
\usepackage{adjustbox}
\usepackage{tikz}
\usetikzlibrary{shapes}
\usepackage{pgfplots}
\usepackage{subcaption}
\usepackage{float}
\theoremstyle{thmstyleone}%
\theoremstyle{thmstyletwo}%

\theoremstyle{thmstylethree}%

\begin{document}

\title[Self-improving AI for spine interventions]{Self-improving AI successfully performs spine interventions}

% AI (Successfully) Performs Spine Interventions

%%=============================================================%%
%% GivenName	-> \fnm{Joergen W.}
%% Particle	-> \spfx{van der} -> surname prefix
%% FamilyName	-> \sur{Ploeg}
%% Suffix	-> \sfx{IV}
%% \author*[1,2]{\fnm{Joergen W.} \spfx{van der} \sur{Ploeg} 
%%  \sfx{IV}}\email{iauthor@gmail.com}
%%=============================================================%%

\author*[1]{\fnm{Blanca} \sur{Inigo}}\email{binigo1@jh.edu}

\author[1]{\fnm{Michelle} \sur{Song}}

\author[1]{\fnm{Zeli} \sur{Ma}}

\author[2]{\fnm{Samuel} \sur{Blake}}

\author[2]{\fnm{Amit} \sur{Jain}}

\author[1]{\fnm{Axel} \sur{Krieger}}

\author*[1]{\fnm{Mathias} \sur{Unberath}}\email{mathias@jhu.edu}

\affil[1]{\orgdiv{Department of Computer Science}, \orgname{Johns Hopkins University}, \orgaddress{\city{Baltimore}, \state{MD}, \country{USA}}}
\affil[2]{\orgdiv{Departments of Orthopaedic Surgery and Neurosurgery}, \orgname{Johns Hopkins Medicine}, \orgaddress{\city{Baltimore}, \state{MD}, \country{USA}}}

\abstract{
Healthcare systems globally face a growing shortage of specialized providers that limits patient access to timely interventional treatment. Automated medical technologies -- such as the Aletta blood draw system (Vitestro B.V.) -- are believed to remedy some of these challenges by letting a single provider supervise several procedures at once. However, true autonomous surgery has not yet witnessed its breakthrough moment. A fundamental barrier lies in how artificial intelligence (AI) to achieve autonomous capabilities is developed: contemporary AI learns from vast amounts of human demonstrations of successes, failures, and recoveries. These data are difficult or impossible to acquire in domains like surgery, where expertise is scarce, experimentation is costly, and failures carry serious consequences.

Here, we present a different paradigm to develop autonomy and demonstrate its efficacy for spine interventions, a high-volume, high-precision domain that demands precise image interpretation and multi-robot control for successful completion. Instead of learning to imitate human behavior via end-to-end learning, we rely on agentic AI with a tool harness that covers procedural knowledge and control of both the imaging device and surgical robot. Given an intervention, an agent first synthesizes publicly available multimodal sources to develop a conceptual understanding of the task and formulate an initial execution strategy. An execution agent then puts this strategy into practice in an interactive, physics-based simulation environment. A separate self-improvement agent analyzes the recorded experience traces, identifies the limitations of the current strategy, and autonomously refines the procedural instructions and tools of the harness. Without any reconfiguration or adaptation, the self-improved system transfers these capabilities from simulation to the real world, successfully completing the requested spine intervention. We show fully autonomous execution of three distinct, high-precision needle-based spine interventions -- transpedicular access, facet joint injection, and transforaminal epidural injection -- on multiple \textit{ex vivo} human specimens. 

With a 91\% success rate across 23 roll-outs, achieved with no expert demonstrations and no real-world training data, our findings suggest that agentic AI, especially when combined with simulation-based self-improvement,  offers a powerful alternative for developing autonomous capabilities in complex physical environments. 
}
 

%%\pacs[JEL Classification]{D8, H51}

%%\pacs[MSC Classification]{35A01, 65L10, 65L12, 65L20, 65L70}

\maketitle

% * Abstract: Communicates the entire paper’s contribution in a condensed, self-contained form. It should tell readers what problem you solved, why it matters, what you developed, and what you demonstrated.
% * Main: Builds the scientific argument that makes your contribution important and convincing. It establishes the clinical need, explains why existing approaches are insufficient, introduces your conceptual advance, and presents the evidence supporting your claims.

\section{Main}\label{sec1}

Delivering specialized interventional care requires considerable clinical expertise, expensive infrastructure, and coordination among healthcare professionals~\cite{mahnken2021cirse}. As demand for these services grows, robotic autonomy could fundamentally change how interventional care is delivered, increasing the capacity of clinical teams while improving procedural consistency and efficiency. X-ray-guided spine interventions represent a particularly compelling opportunity for autonomy given their high procedural volume and demanding precision requirements, with the additional benefit of reducing occupational radiation exposure by allowing clinicians to step away from the patient's bedside. However, these interventions are particularly challenging to automate, as they require inferring three-dimensional instrument-to-anatomy relationships from sequential two-dimensional X-ray projections and coordinating imaging systems with precise instrument navigation in close proximity to critical structures.

% We thought we could only get there via observation but that’s wrong (from the discussion)
How to develop a system capable of autonomously performing a full intervention is not currently known. Surgical robotics has progressively evolved from tele-operated systems, first towards automation and more recently towards autonomous execution of increasingly complex yet still bounded tasks, including suturing, tissue manipulation, and multi-step surgical tasks~\cite{ostrander2024autonomous, kim2025srth, wei2026sharpsurg}. These advances have largely been enabled by task-specific engineering and machine learning from expert demonstrations or simulated experience via end-to-end training of neural networks, e.\,g., via imitation learning. Although effective within their intended operating conditions, these approaches struggle when encountering even minor differences from the training conditions, such as unfamiliar anatomy, new equipment configurations, or unseen conditions that may arise from incorrect system behavior. Capturing this diversity in training datasets is particularly challenging in procedural medicine, where complex cases are underrepresented, and opportunities for experimentation are constrained by patient safety. Moreover, retrospective observations cannot offer the interactive experience through which the most robust strategies may be discovered and refined, and through which error recovery can be practiced. The dependence on human-generated experience and task-specific engineering thus remains a fundamental barrier to developing surgical autonomy at the scale required to address the growing demand for interventional care.

\begin{figure}[t]
    \centering
    \includegraphics[width=1\linewidth]{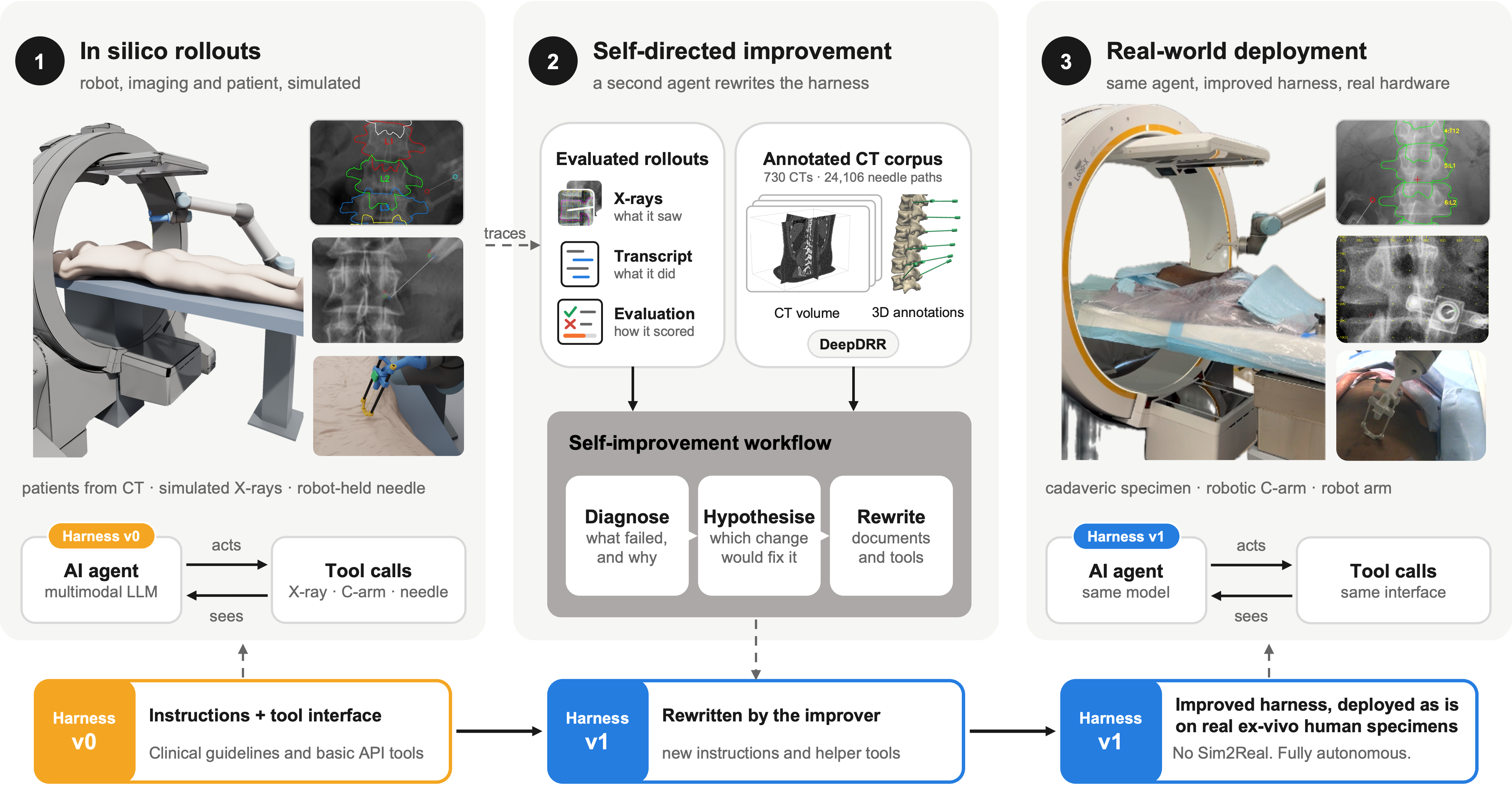}
    \caption{\textbf{Workflow for developing interventional autonomy through self-improvement in simulation.} \textbf{(1) In silico roll-outs.} An AI agent, building on a multimodal large language model (LLM), performs a needle intervention in a simulated operating room. Its behavior is set by a harness initially created from clinical guidelines and basic API tools. \textbf{(2) Self-directed improvement.} The agent improves its own strategy and harness given the traces from the simulated roll-outs in a physics-based simulation environment where ground truth is perfectly known. \textbf{(3) Real-world deployment.} The self-improved AI agent operates on a cadaveric specimen with a real robotic C-arm and robot arm.}
    \label{fig:workflow_overview}
\end{figure}

Here, we present a different paradigm to develop autonomy that does not require any human demonstrations nor task-specific end-to-end model training (Fig.~\ref{fig:workflow_overview}). Equipped with procedural knowledge and domain-specific tooling, we task general-purpose artificial intelligence (AI) agents to, first, formulate an initial strategy for a given intervention, and second, execute it across multiple simulated trials in an interactive, physics-based simulation environment, thereby creating rich experience that records both successes and failures. Drawing on this accumulated experience, a self-improvement agent analyzes these traces, identifies limitations in the existing strategy, and autonomously refines the procedural instructions and computational tools that are available to the agent via the agentic harness. The self-improved system is then deployed directly on physical robotic systems, without any further reconfiguration, refinement, or training.

Our experiments establish two key findings. First, self-directed experience improves procedural performance in simulation across interventions with distinct anatomical targets and execution requirements. Second, the capabilities acquired through simulation-based practice enable successful autonomous execution in the physical world. We demonstrate this across three high-precision spine interventions -- transpedicular access, facet joint injection, and transforaminal epidural injection -- on multiple \textit{ex vivo} human specimens, achieving a 91\% success rate across 23 attempts. These findings establish self-directed simulated experience as a powerful means of developing autonomous capabilities in complex physical environments where acquiring human demonstrations is costly, impractical, or even impossible.

%DISCUSSION - TAKEAWAYS

\section{Agentic autonomy for X-ray guided interventions}

Efforts towards procedural autonomy in X-ray guided interventions have moved beyond automated trajectory planning and execution~\cite{inigo2026spinedart, gao2022fluoroscopy} and towards partially autonomous intraoperative capabilities. Killeen et al.~\cite{killeen2025intelligent} developed a system for language control of a robotic X-ray imaging system to acquire patient-specific viewpoints using foundation models and digital twin representations, while imitation learning has been explored to automate instrument positioning under fluoroscopic guidance in simulation~\cite{klitzner2026investigating}. However, the emergence of general-purpose AI agents now unlocks the opportunity to unify these capabilities into a single autonomous system capable of solving long-horizon, multi-step interventions. Our system coordinates multiple interventional robots to complete an intervention without requiring task-specific training or model adaptation to overcome the sim-to-real gap.

We develop an agentic framework for autonomous X-ray-guided interventions in which a general-purpose AI agent orchestrates robotic imaging and instrument manipulation to achieve a specified clinical objective (Fig.~\ref{fig:workflow_overview}). The framework comprises three stages: the translation of clinical knowledge into a procedure-specific agentic harness, the autonomous refinement of this harness through simulated experience, and its subsequent deployment in the real world. The harness encompasses procedural instructions, anatomical objectives, safety constraints, and domain-specific computational tools that enable the agent to interact with the interventional environment.

Our interventional simulation environment, built in IsaacSim~\cite{gao2026isaacsim}, comprises a mobile robotic X-ray imaging system (Loop-X, Brainlab~\cite{brainlab_loopx}) and a robotic manipulator (UR5, Universal Robots~\cite{universalrobots_ur5}) equipped with a custom-made needle guide. Through a set of callable tools, the agent can reposition the imaging system, acquire fluoroscopic~\cite{unberath2018deepdrr} and RGB images (from two RGB cameras mounted alongside the detector panel), manipulate the needle guide, and run inference on an in-house vertebra segmentation model on X-ray images. These tools abstract the complexities of low-level robotic control, allowing the agent to reason at the level of procedural objectives and spatial relationships. The agent may develop additional tools to support spatial reasoning or image analysis. Throughout an intervention, the agent maintains a record of its observations, actions, and execution outcomes, which informs subsequent decisions. This enables the agent to determine when additional imaging is required, identify suitable instrument trajectories, and revise its strategy in response to environmental constraints. Imaging and manipulation thus become complementary capabilities that the agent coordinates throughout the intervention, rather than independently automated tasks.

\begin{figure}[!htbp]
    \centering
    \includegraphics[width=1\linewidth]{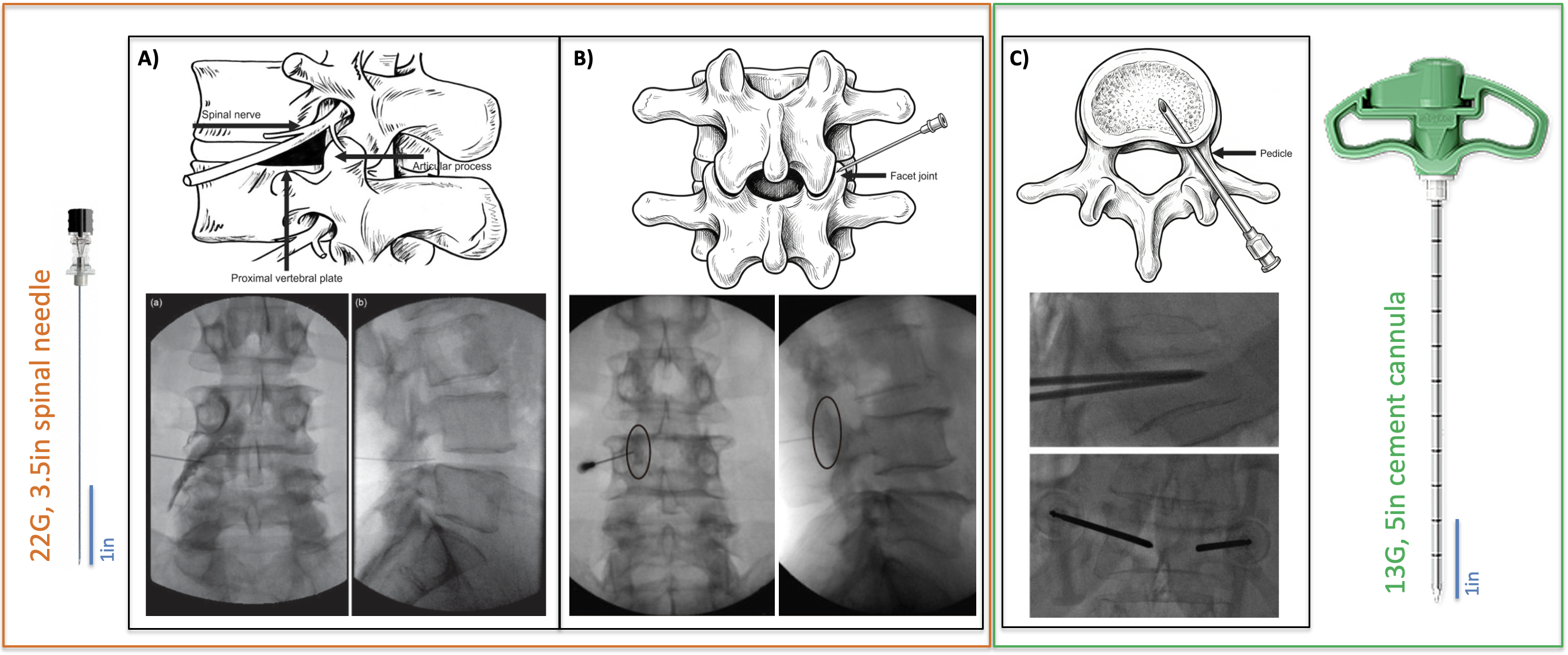}
    \caption{\textbf{Anatomical targets and fluoroscopic guidance of the three spine interventions.} \textbf{a}, Transforaminal epidural steroid injection (TFESI), targeting the ``Kambin triangle''. \textbf{b}, Facet joint injection (FJI). \textbf{c}, Transpedicular vertebral access for vertebroplasty. Anatomical illustrations (top) depict the procedure-specific targets and access routes, while representative anteroposterior and lateral fluoroscopic images (bottom) show clinical instrument placement. At each side, the corresponding surgical tools used for TFESI and FJI (left), and for vertebroplasty (right).}
    \label{fig:spine_interventions}
\end{figure}

To evaluate the versatility of the framework, we selected three high-precision needle-based spine interventions with distinct anatomical targets, access trajectories, and procedural constraints: transpedicular access, facet joint injection, and transforaminal epidural injection. \textit{Percutaneous transpedicular access} requires navigating a narrow osseous corridor to reach the vertebral body while avoiding cortical breach~\cite{jay2013vertebroplasty}. \textit{Facet joint injection} requires targeting the small intra-articular space between adjacent articular processes, whose geometry and orientation vary across vertebral levels~\cite{won2020facet}. \textit{Transforaminal epidural injection} through Kambin's triangle requires careful needle placement in the lower neural foramen below the exiting nerve root and away from the radiculomedullary vessels~\cite{lumbar2022transforaminal}. Each intervention presents different requirements for anatomical interpretation, imaging viewpoint selection, trajectory planning, and placement evaluation (Fig.~\ref{fig:spine_interventions}).

\section{Self-improvement via self-directed experience}

\begin{figure}[t]
    \centering
    \includegraphics[width=1\linewidth]{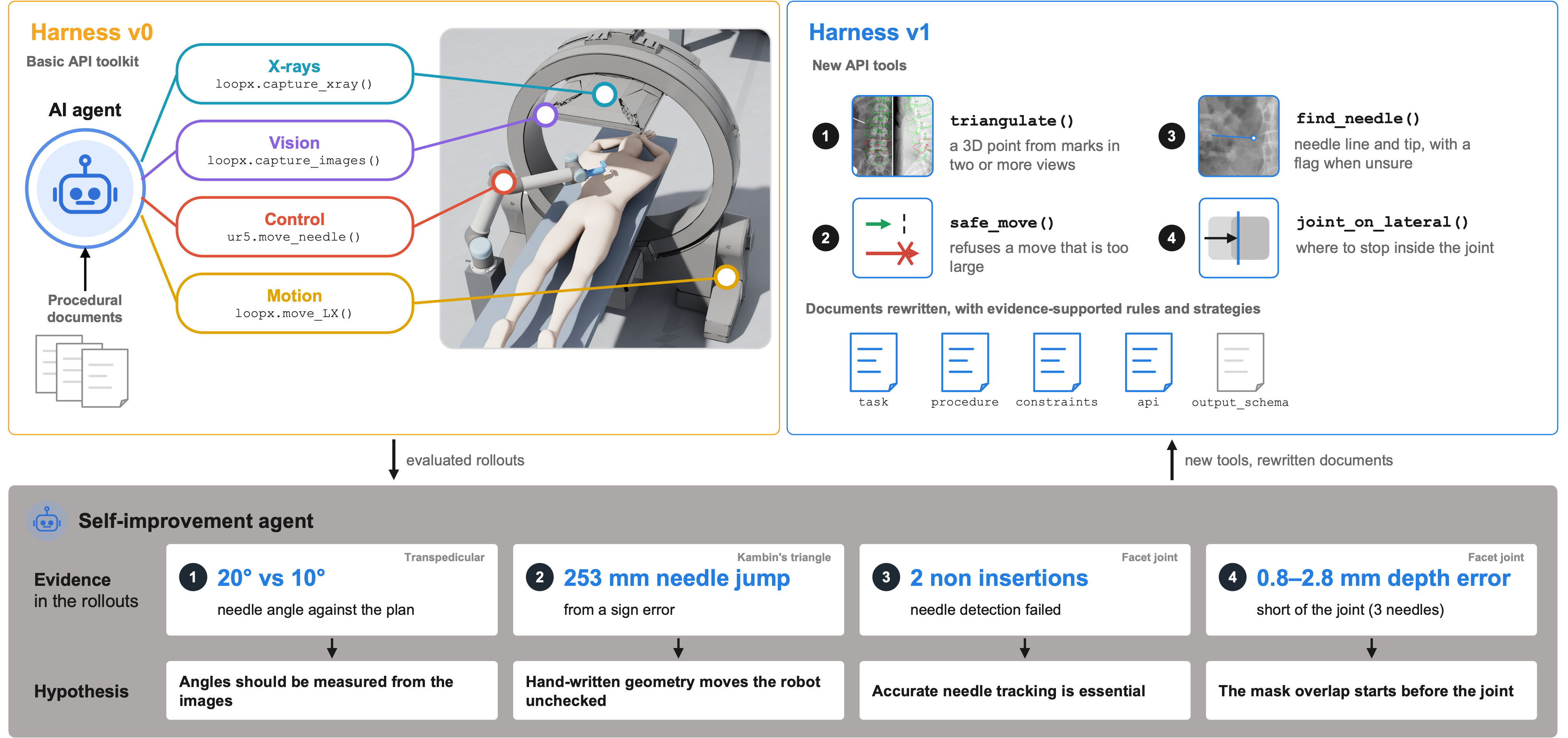}
    \caption{\textbf{Self-improvement of the agentic harness.} \textbf{Top left:} the initial harness (v0) gives the agent procedural documents derived from clinical guidelines and a basic toolkit for X-ray and camera acquisition, motion of the imaging system, and needle control. \textbf{Bottom:} the self-improvement agent reads the evaluated roll-outs and states hypotheses about their failures; four example hypotheses with corresponding evidence. \textbf{Top right:} the improved harness (v1) adds tools written and tested by the agent and rewrites the procedural documents.}
    \label{fig:selfimprovement}
\end{figure}

For each intervention, the agent started from an initial harness (Fig.~\ref{fig:selfimprovement}): procedural instructions derived from clinical guidelines and a basic set of tools to acquire images and to move the imaging system and the needle guide. With this harness, it performed several simulated interventions on anatomical models derived from different patient CT scans and at different vertebral levels. Because in the simulation environment all quantities are perfectly observed, every roll-out is evaluated automatically (Methods) and stored as a trace of what the agent observed, what it did, and how the placement ended. The initial harness was sufficient for a successful placement in some cases. In others, the agent reached situations that the guidelines did not cover, where the agent considered that the steps to follow were uncertain or unsafe.

A \textit{self-improvement agent} then analyzed these traces and their evaluation. It runs on the same model as the agent that performs the interventions (Fable 5.2~\cite{anthropic2026fable52}), but this time its goal is to refine the harness that the execution agent will use to perform interventions. For each limitation that it found, it proposed a change to the procedural instructions or to the tools, and tested the change before keeping it. For these tests, it could simulate X-ray images of the anatomical models~\cite{unberath2018deepdrr}, with and without a correctly placed needle. Some limitations came from the procedural instructions: for example, the agent set its working viewpoints from textbook angles instead of measuring them in the images. Others came from the tools: for example, the agent repeatedly wrote new code and used it without validation, which led to unreliable needle detection. In response, the \textit{self-improvement agent} rewrote the procedural instructions and implemented validated geometric tools (Fig.~\ref{fig:selfimprovement}).

\begin{figure}[t]
    \centering
    \includegraphics[width=1\linewidth]{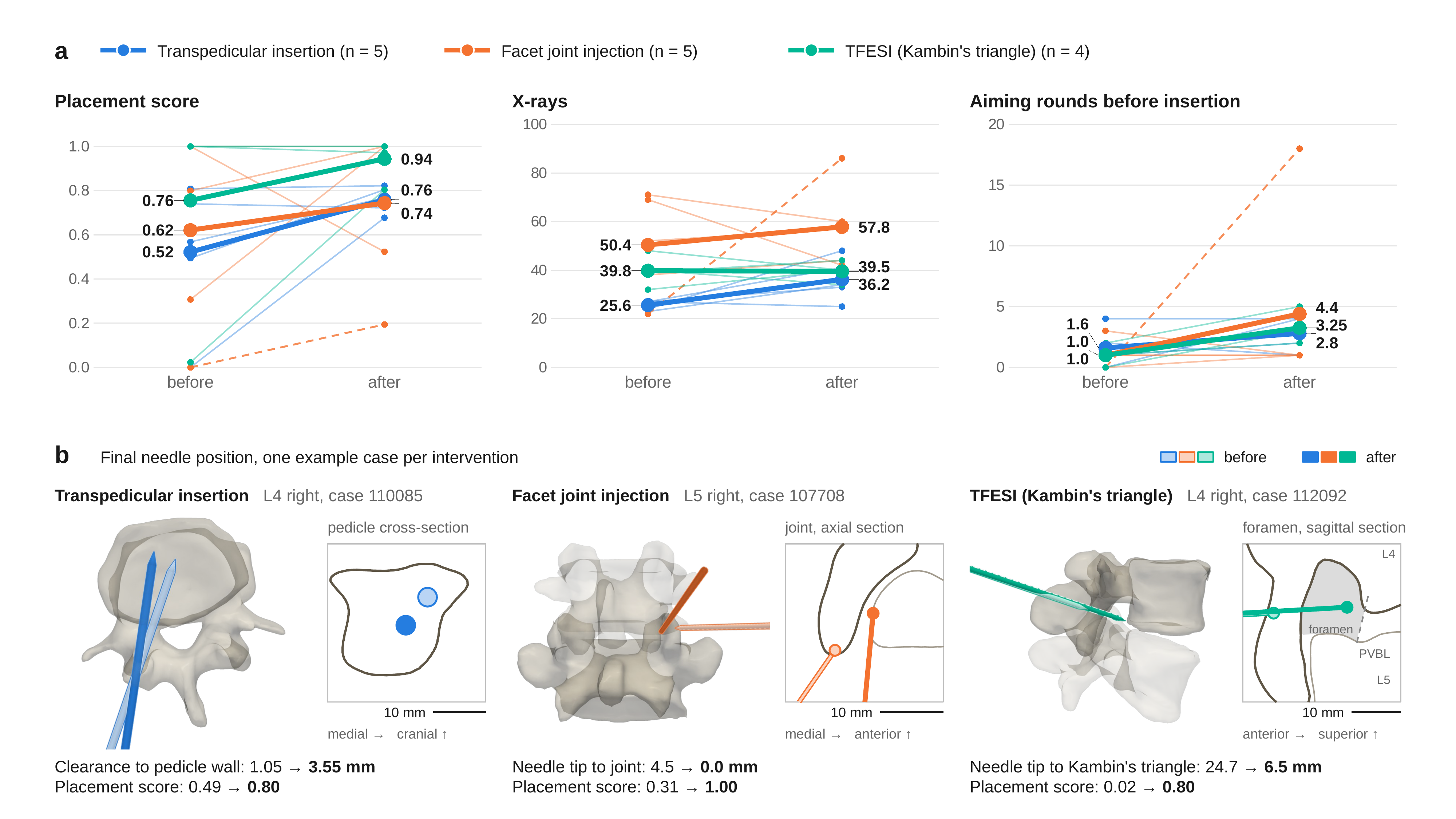}
    \caption{\textbf{The initial and the improved harness on the same held-out simulated cases.} \textbf{a}, Placement score, number of X-rays and number of aiming rounds before insertion, before and after self-improvement. Thick lines are means per intervention and thin lines are single cases. The dashed line is the facet joint case in which the agent gave up before aiming with the initial harness. \textbf{b}, Final needle position in one example case per intervention, before (pale) and after (solid) self-improvement, as a 3D render and as a section through the target.}
    \label{fig:before_after}
\end{figure}

We compared the initial and the improved harness on the same set of unseen simulated cases (Fig.~\ref{fig:before_after}). The mean placement score (Methods), which is 0 for a failed placement and 1 for a needle at its target, rose from 0.62 to 0.81, and the mean rose in each of the three interventions. Both placements that failed with the initial harness were completed with the improved one; seven cases improved, six were unchanged, and one became worse. The gain was concentrated in the cases that the initial harness handled worst (Fig.~\ref{fig:before_after}b).

\begin{figure}[!htbp]
    \centering
    \includegraphics[width=1\linewidth]{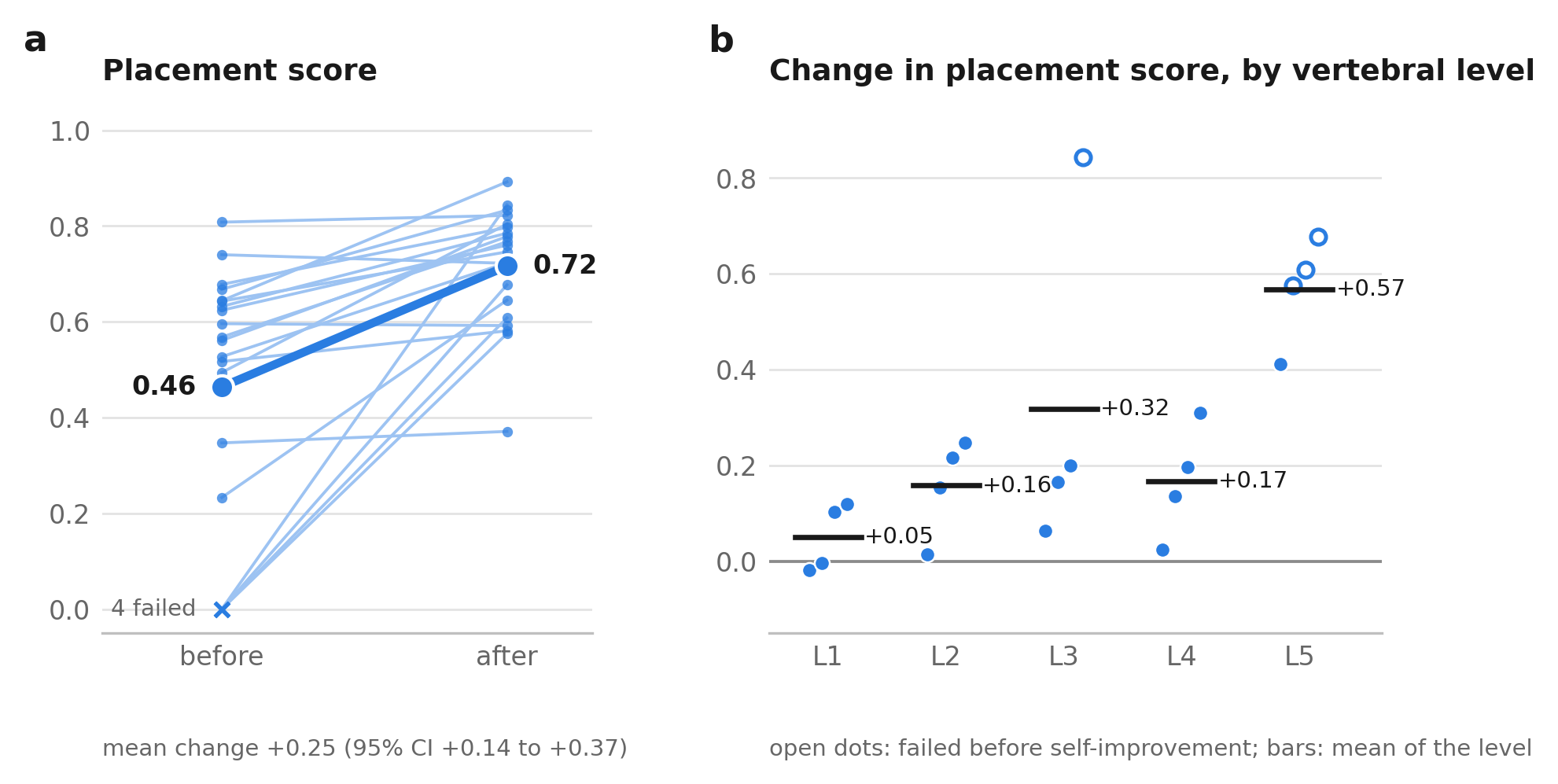}
    \caption{\textbf{Extended comparison of the initial and the improved harness on transpedicular access.} Comparison on 20 held-out simulated cases (four per lumbar level); mean paired difference $+0.25$, $P<0.001$, exact two-sided paired sign-flip permutation test, $n=20$. \textbf{a}, Placement score of each case before and after self-improvement; crosses are failed placements and the thick line is the mean. \textbf{b}, Change in placement score of each case, by vertebral level; open dots are cases that failed with the initial harness and bars are the means per level.}
    \label{fig:va_extended}
\end{figure}

Because five cases per intervention are few, we extended the comparison for transpedicular access to 20 held-out simulated cases, four at each lumbar level from L1 to L5 and on either side, to test whether the improvement holds across the population of cases (Fig.~\ref{fig:va_extended}). The mean placement score rose from 0.46 to 0.72, a mean paired difference of $+0.25$ (standard deviation 0.25; 95\% confidence interval $+0.14$ to $+0.37$; $P<0.001$, exact paired sign-flip permutation test). Fifteen cases improved, five were unchanged and none became worse, and all four placements that failed with the initial harness were completed with the improved one. Beyond the recovered failures, the placement score increased in all other cases where the needle was placed with both harnesses (from 0.58 to 0.73). The mean score rose at every level, least at L1 ($+0.05$) and most at L5 ($+0.57$), where three of the four placements had failed with the initial harness.

The improved harness also changed how the agent works. It adjusted its aim in about three times as many rounds before inserting the needle, while the number of X-rays, the duration, and the cost of an intervention stayed similar. This suggests that the improved needle placement came from more frequent measurement and correction of the trajectory rather than from longer interventions.

\section{Immediate transfer to the real world}

\begin{figure}[t]
    \centering
    \includegraphics[width=1\linewidth]{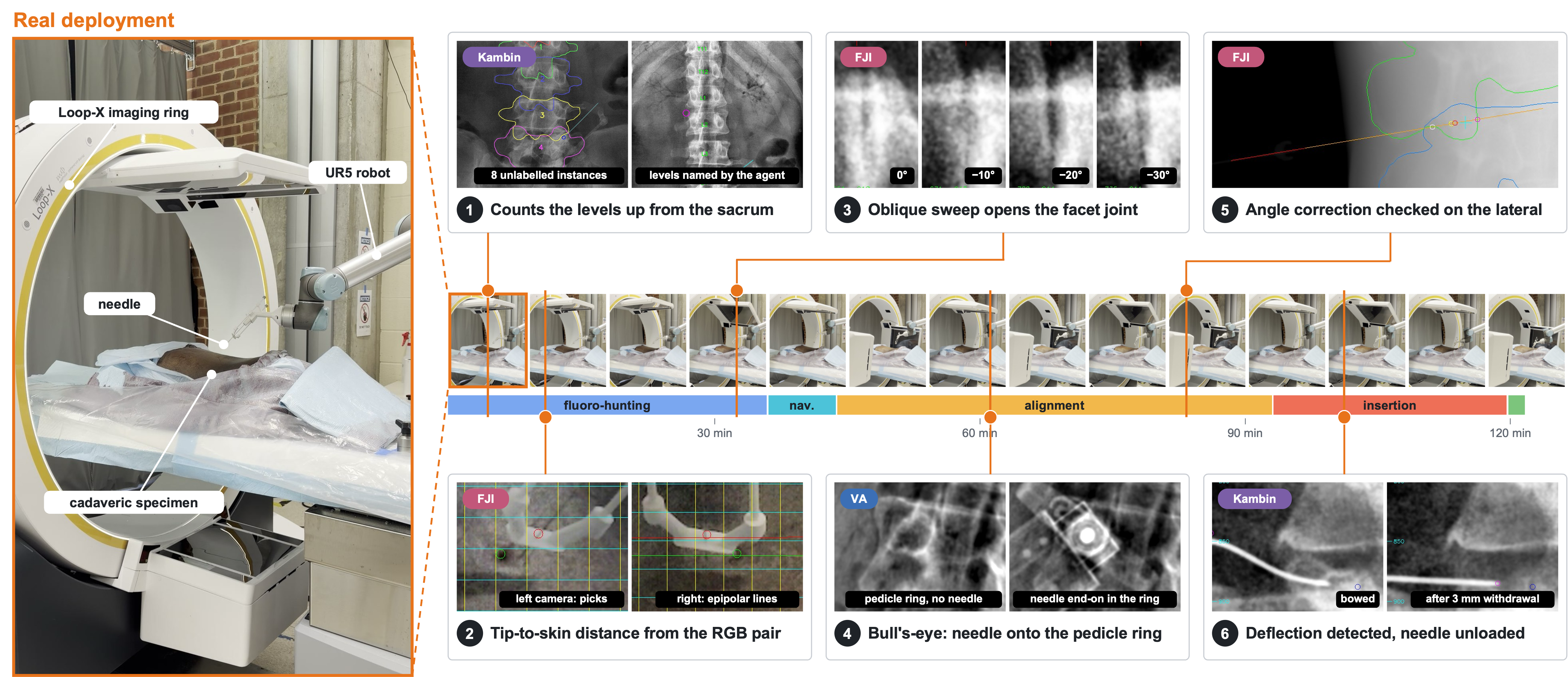}
    \caption{\textbf{Deployment of the self-improved agent on the real system.} \textbf{Left:} the experimental setup: Loop-X imaging system, UR5 manipulator holding the needle, and \textit{ex vivo} specimen. \textbf{Center:} sampled events that occurred during the interventions, where the agent adapted to unexpected conditions (1 and 6), ensured patient safety (2), corrected trajectory errors or deviations (5), and executed interesting fluoro-hunting strategies to find the working viewpoints (3 and 4).}
    \label{fig:real_deployment}
\end{figure}

We then asked whether the harness -- improved in simulation -- works on real hardware and human tissue. For each intervention, the improved system was connected to a physical robotic X-ray system and robot arm and performed the procedure on \textit{ex vivo} human specimens (Fig.~\ref{fig:real_deployment}). The agent received no real-world training data, and its harness was not adapted to the specimens. The only addition was a short document that tells the agent what is different on the real system: an operator can refuse any motion or X-ray request, the Loop-X range of motion is limited to prevent collisions, the UR5 rejects motions that are out of reach or close to singularity, etc. We performed seven end-to-end experiments each for TFESI and FJI, and nine for transpedicular access.
%The transpedicular experiments stopped before needle insertion, because the robot cannot drive a needle through bone. 
After each experiment, a CT scan was acquired with the needle in place, and the final needle position was measured against the anatomy. A resident specialized in orthopedic surgery and spine interventions, supervised by an attending spine surgeon, assessed the clinical success of the final needle placements.

\begin{figure}[!htbp]
    \centering
    \includegraphics[width=0.45\linewidth]{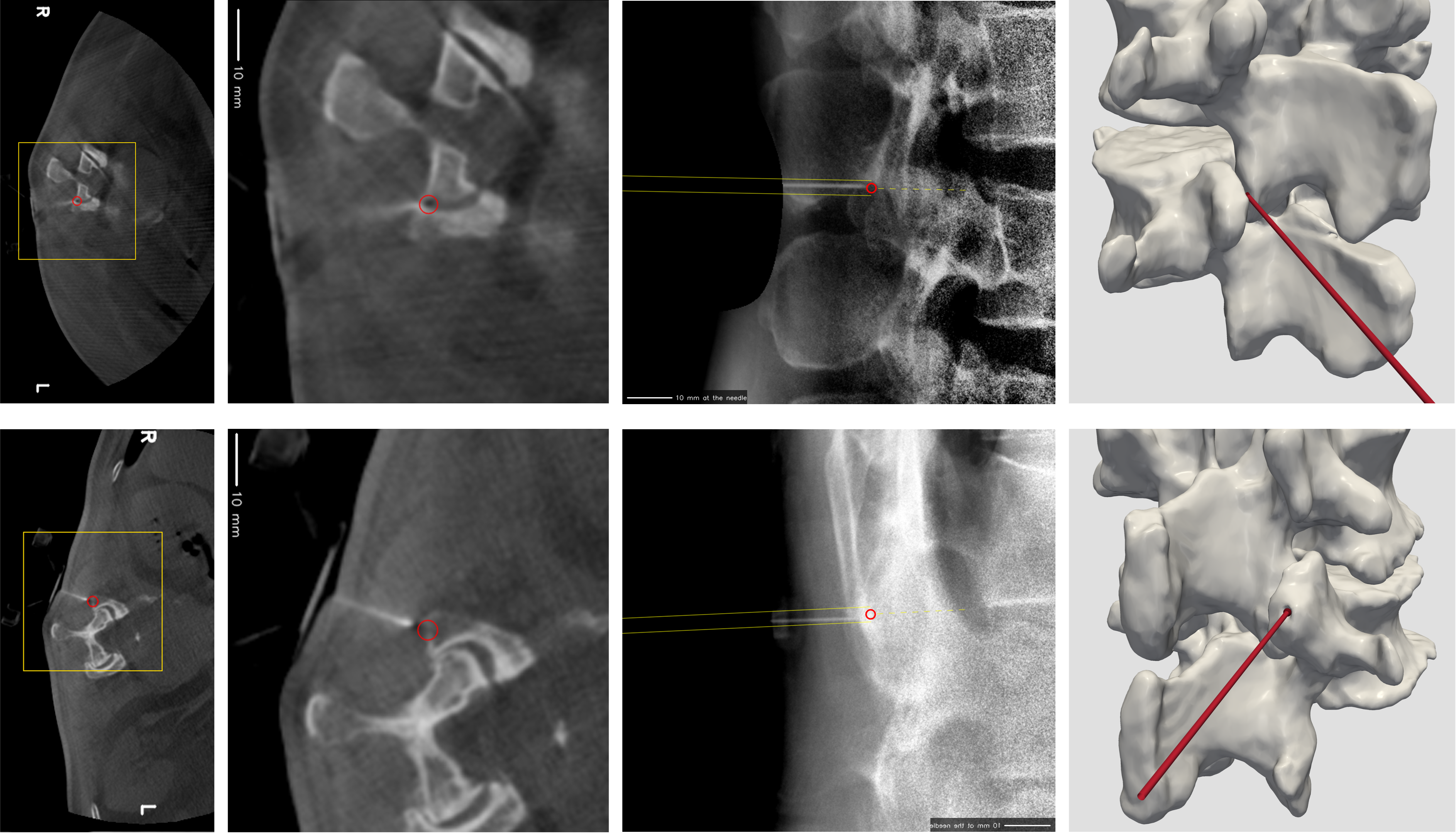}\hfill
    \includegraphics[width=0.54\linewidth]{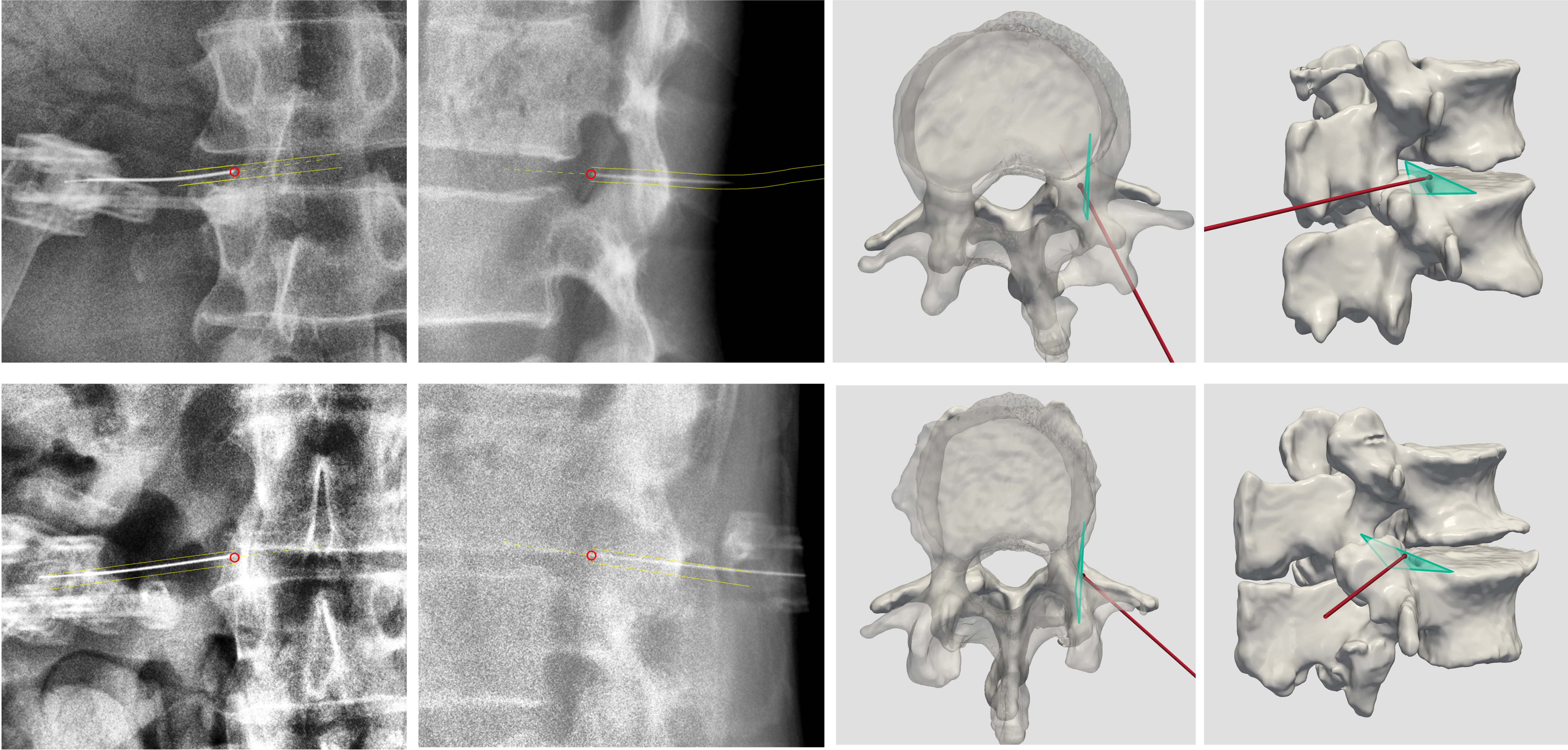}
    \caption{\textbf{Representative needle placements by the self-improved agent on \textit{ex vivo} human specimens.} \textbf{a}, Facet joint injection (left image). \textbf{b}, Transforaminal epidural injection through Kambin's triangle (right image). The top row shows the best roll-out and the bottom row the worst one.}
    \label{fig:FJI_TFESI_results}
\end{figure}

The agent achieved a 91.3\% success rate across a total of 23 attempts (Table~\ref{tab:exvivo_summary}). In transpedicular access, eight of nine placements across two specimens were successful, both in terms of pedicle clearance and tip placement (Table~\ref{tab:cadaver_va}). In facet joint injection, six of seven were successful: the needle tip was inside the joint space or within 1.5~mm of it in five of them (Table~\ref{tab:cadaver_fji}, Fig.~\ref{fig:FJI_TFESI_results}a). In transforaminal epidural injection, all seven were successful: the needle either passed through Kambin's triangle (four placements) or stopped within about 2~mm of it (three placements) (Table~\ref{tab:cadaver_kambin}, Fig.~\ref{fig:FJI_TFESI_results}b).

\begin{table}[!htbp]
\centering
\small
\setlength{\tabcolsep}{4pt}
\renewcommand{\arraystretch}{1.15}

\caption{\textbf{Autonomous needle placements on \textit{ex vivo} human specimens.} Results of the self-improved agent per intervention. $n$: number of placements. Clinical success: placements judged successful in the CT scan acquired after the placement. Accuracy: mean clearance and tip placement scores for transpedicular access, and mean distance from the needle tip to the target for the injections (unsigned for Kambin's triangle). X-rays, time and cost are means per placement. Results per placement are in Tables~\ref{tab:cadaver_va} to \ref{tab:cadaver_kambin}.}
\label{tab:exvivo_summary}

\begin{tabular}{@{}lcccccc@{}}
\toprule
Intervention & $n$ & \makecell{Clinical\\success} & Accuracy & X-rays & \makecell{Time\\(min)} & \makecell{Cost\\(\$)} \\
\midrule
Transpedicular access & 9 & 8/9 & 0.69 / 0.69 & 19.7 & 46 & 11.09 \\
Facet joint injection & 7 & 6/7 & 1.9~mm & 67.7 & 121 & 40.72 \\
Transforaminal epidural injection & 7 & 7/7 & 2.6~mm & 65.4 & 141 & 35.37 \\
\midrule
Total & 23 & 21/23 & & & & \\
\bottomrule
\end{tabular}
\end{table}

\begin{table}[!htbp]
\centering
\small
\setlength{\tabcolsep}{4pt}
\renewcommand{\arraystretch}{1.15}

\caption{\textbf{Autonomous transpedicular access on \textit{ex vivo} human specimens.} Placement accuracy and execution efficiency of the self-improved agent in nine experiments on two specimens. Clearance score and tip placement score are defined in Methods.}
\label{tab:cadaver_va}

\begin{tabular}{@{}cc rr c rrrr@{}}
\toprule
& & \multicolumn{3}{c}{Accuracy} & \multicolumn{4}{c}{Efficiency} \\
\cmidrule(lr){3-5}
\cmidrule(lr){6-9}

Specimen & Level & \makecell{Clearance\\score} & \makecell{Tip\\placement} & \makecell{Clinical\\success} & X-rays & \makecell{Time\\(min)} & \makecell{Output\\(k tokens)} & \makecell{Cost\\(\$)} \\
\midrule
\multirow{4}{*}{Spec.\ 1}
 & L1 & 0.00 & 0.23 & $\times$ & 18 & 58 & 119.0 & 14.26 \\
 & L2 & 0.93 & 0.84 & $\checkmark$ & 14 & 37 & 69.5 & 8.58 \\
 & L3 & 0.80 & 0.87 & $\checkmark$ & 24 & 36 & 77.2 & 8.83 \\
 & L4 & 0.69 & 0.71 & $\checkmark$ & 27 & 54 & 80.1 & 10.88 \\
\midrule
\multirow{5}{*}{Spec.\ 2}
 & T12 & 0.68 & 0.67 & $\checkmark$ & 19 & 37 & 74.3 & 9.08 \\
 & L1 & 0.85 & 0.79 & $\checkmark$ & 22 & 43 & 102.4 & 14.62 \\
 & L2 & 0.58 & 0.63 & $\checkmark$ & 19 & 35 & 85.6 & 11.55 \\
 & L3 & 0.88 & 0.95 & $\checkmark$ & 17 & 70 & 145.5 & 13.15 \\
 & L4 & 0.78 & 0.48 & $\checkmark$ & 17 & 43 & 69.5 & 8.84 \\
\midrule
\multicolumn{2}{l}{\textbf{Mean / Total}} & \textbf{0.69} & \textbf{0.69} & \textbf{8/9} & 19.7 & 46 & 91.5 & 11.09 \\
\bottomrule
\end{tabular}
\end{table}

\begin{table}[!htbp]
\centering
\small
\setlength{\tabcolsep}{4pt}
\renewcommand{\arraystretch}{1.15}

\caption{\textbf{Autonomous facet joint injections on \textit{ex vivo} human specimens.} \textit{Tip to joint}: distance from the needle tip to the joint space (0 inside it). $^{*}$\,Left side (all others right). $^{\dagger}$\,Facet joint hypertrophy.}
\label{tab:cadaver_fji}

\begin{tabular}{@{}ll rc rrrr@{}}
\toprule
& & \multicolumn{2}{c}{Accuracy} & \multicolumn{4}{c}{Efficiency} \\
\cmidrule(lr){3-4}
\cmidrule(lr){5-8}

Specimen & Level & \makecell{Tip to\\joint (mm)} & \makecell{Clinical\\success} & X-rays & \makecell{Time\\(min)} & \makecell{Output\\(k tokens)} & \makecell{Cost\\(\$)} \\
\midrule
\multirow{5}{*}{Spec.\ 3} & L1 & 0.0 & $\checkmark$ & 42 & 137 & 312.9 & 29.98 \\
 & L2 & 5.7 & $\checkmark$ & 67 & 119 & 335.4 & 39.95 \\
 & L3 & 1.4 & $\checkmark$ & 52 & 77 & 244.4 & 23.76 \\
 & L1$^{*}$ & 1.5 & $\checkmark$ & 64 & 88 & 430.9 & 50.19 \\
 & L2$^{*}$ & 0.0 & $\checkmark$ & 58 & 147 & 435.2 & 59.51 \\
\midrule
\multirow{2}{*}{Spec.\ 4}
 % & T11$\ddagger$ & - & $\times$ & - & - & - & - \\
 & T12 & 0.0 & $\checkmark$ & 99 & 135 & 509.6 & 48.48 \\
 & L1$^{\dagger}$ & 4.5 & $\times$ & 92 & 148 & 385.7 & 33.16 \\
\midrule
\multicolumn{2}{l}{\textbf{Mean}} & 1.9 & 6/7 & 67.7 & 121 & 379.2 & 40.72 \\
\bottomrule
\end{tabular}
\end{table}

\begin{table}[!htbp]
\centering
\small
\setlength{\tabcolsep}{4pt}
\renewcommand{\arraystretch}{1.15}

\caption{\textbf{Autonomous transforaminal epidural injections through Kambin's triangle on \textit{ex vivo} human specimens.} \textit{Tip to Kambin's triangle}: distance from the needle tip to the triangle, negative when the needle has passed through the triangle and positive when it has not. $^{*}$\,Mean of the unsigned distances.}
\label{tab:cadaver_kambin}

\begin{tabular}{@{}ll rc rrrr@{}}
\toprule
& & \multicolumn{2}{c}{Accuracy} & \multicolumn{4}{c}{Efficiency} \\
\cmidrule(lr){3-4}
\cmidrule(lr){5-8}

Specimen & Level & \makecell{Tip to Kambin's\\triangle (mm)} & \makecell{Clinical\\success} & X-rays & \makecell{Time\\(min)} & \makecell{Output\\(k tokens)} & \makecell{Cost\\(\$)} \\
\midrule
\multirow{3}{*}{Spec.\ 3} & L1 & $-$1.9 & $\checkmark$ & 58 & 125 & 380.9 & 26.58 \\
 & L2 & $-$1.6 & $\checkmark$ & 76 & 122 & 320.7 & 20.81 \\
 & L3 & 0.8 & $\checkmark$ & 48 & 108 & 351.3 & 23.34 \\
% & L1 & $-$5.5 & $\checkmark$ & 47 & 92 & 415.0 & 32.79 \\
\midrule
\multirow{4}{*}{Spec.\ 4} & T12 & $-$2.9 & $\checkmark$ & 79 & 167 & 479.3 & 35.94 \\
 & L1 & 2.1 & $\checkmark$ & 80 & 176 & 574.5 & 46.49 \\
 & L2 & 0.7 & $\checkmark$ & 77 & 210 & 754.1 & 63.63 \\
 & L3 & $-$5.4 & $\checkmark$ & 58 & 125 & 440.8 & 33.43 \\
\midrule
\multicolumn{2}{l}{\textbf{Mean}} & 2.6$^{*}$ & 7/7 & 65.4 & 141 & 464.6 & 35.37 \\
\bottomrule
\end{tabular}
\end{table}

\begin{figure}[!htbp]
    \centering
    \includegraphics[width=0.8\linewidth]{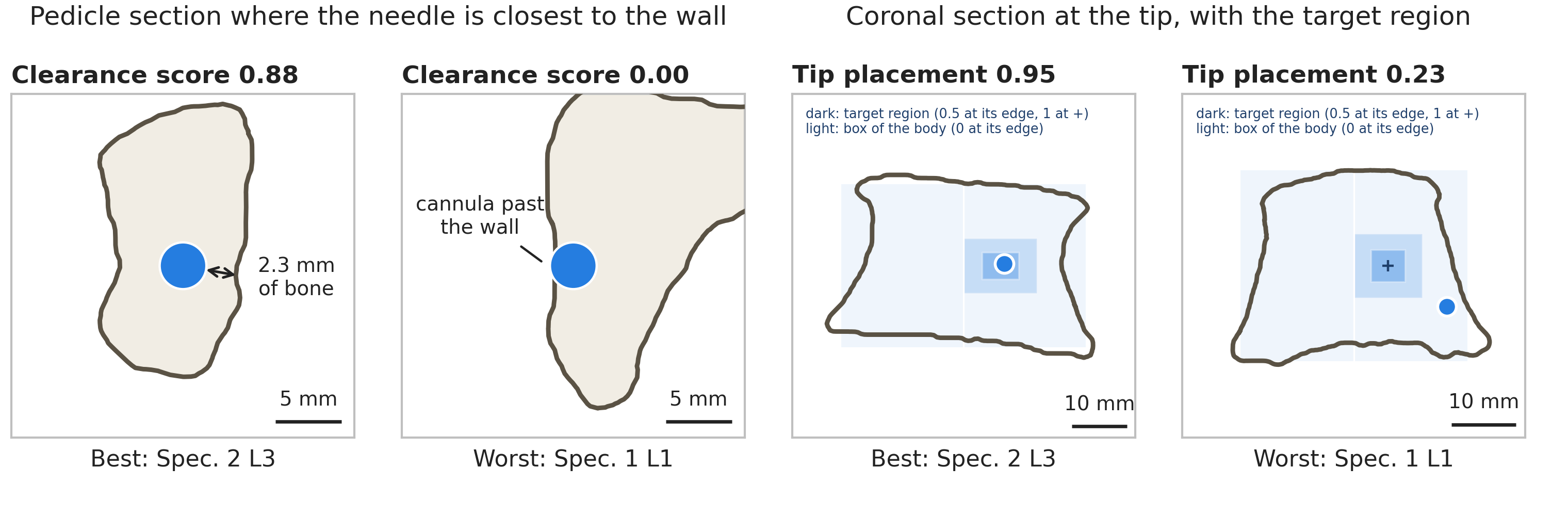}
    \caption{\textbf{Representative transpedicular placements on \textit{ex vivo} human specimens.} Projected needle placements illustrating pedicle clearance and tip positioning within the vertebral body. The needle stops at the skin, and its trajectory is extrapolated to reach the vertebral body.}
    \label{fig:cadaver_VA}
\end{figure}

The two failures were of different kinds. One transpedicular needle was aimed along a path that left no clearance to the pedicle wall (Fig.~\ref{fig:cadaver_VA}). One facet joint needle stopped 4.5~mm from the joint in a specimen with facet joint hypertrophy, where the joint space is hard to see in X-rays. 

\begin{figure}[!htbp]
    \centering
    \includegraphics[width=0.8\linewidth]{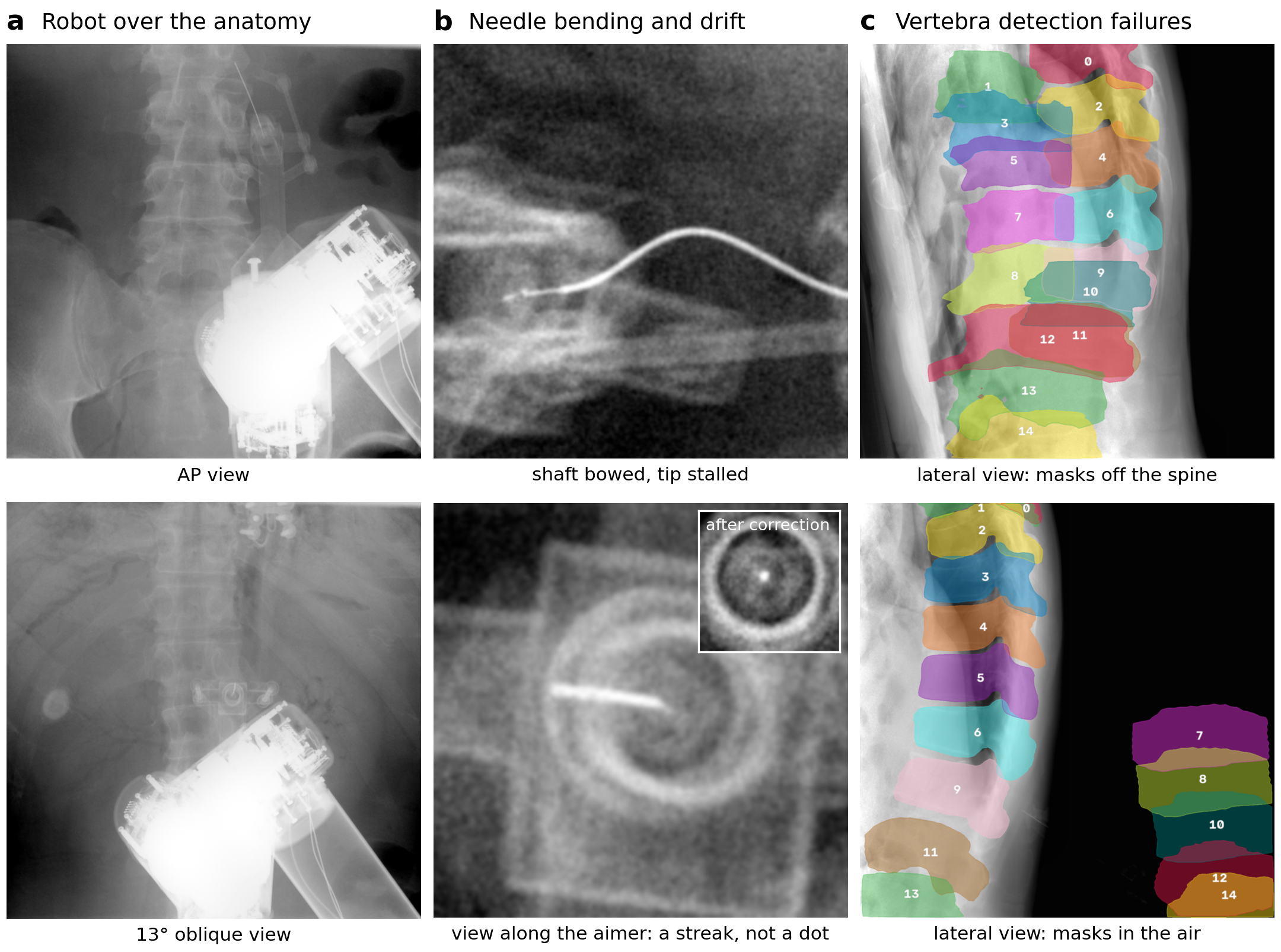}
    \caption{\textbf{Conditions that the agent had to adapt to in the real roll-outs.} \textbf{a}, The UR5 occludes the anatomy in the X-ray images. \textbf{b}, The needle bends and drifts in tissue. \textbf{c}, Incorrect vertebra detections.}
    \label{fig:real_conditions}
\end{figure}

The real setting differed from the simulation in ways the agent had not practiced: different needles and needle holders, the robot arm hiding part of the anatomy in the X-rays, needles that bent in tissue, segmentation and needle detection tools that failed on some images, and changes during the procedure such as the robot being moved by hand or the range of the imaging system being limited to avoid collisions. In these situations the agent took further X-rays, checked the output of its tools against the images, and corrected its plan, and it completed the placement in all roll-outs (Fig.~\ref{fig:real_conditions}).

%% RUNS ON CADAVER BEFORE SELF IMPROVEMENT !!
% \begin{table*}[h]
% \centering
% \small
% \setlength{\tabcolsep}{4pt}
% \renewcommand{\arraystretch}{1.15}

% \caption{Cadaver runs using Fable 5.2.}
% \label{tab:cadaver}

% \begin{tabular}{@{}ll rrcc rrr@{}}
% \toprule
% & & \multicolumn{4}{c}{Accuracy}
%     & \multicolumn{3}{c}{Efficiency} \\
% \cmidrule(lr){3-6}
% \cmidrule(lr){7-9}

% Specimen & Level
% & \makecell{Entry\\offset (mm)}
% & \makecell{Clearance\\ratio}
% & \makecell{Accurate\\placement}
% & \makecell{Strict\\success}
% & X-rays
% & \makecell{Output\\(k tokens)}
% & \makecell{Cost\\(\$)} \\
% \midrule

% \multirow{3}{*}{Spec.\ 1}
% & L2$^{\dagger}$ & 12.5 & -- & -- & --
% & 16 & 148.1 & 9.95 \\
% & L3 & 1.7 & 0.04 & $\times$ & $\times$
% & 8 & 123.5 & 7.76 \\
% & L4 & 3.4 & 0.46 & $\checkmark$ & $\checkmark$
% & 15 & 132.8 & 8.96 \\
% \midrule

% \multirow{3}{*}{Spec.\ 2}
% & T12 & 4.9 & 0.08 & $\checkmark$ & $\times$
% & 12 & 134.5 & 8.30 \\
% & L2 & 1.6 & 0.51 & $\checkmark$ & $\checkmark$
% & 14 & 126.6 & 8.33 \\
% & L3$^{\ddagger}$ & 2.2 & 0.53 & $\checkmark$ & $\checkmark$
% & 20 & 92.5 & 10.14 \\
% \midrule

% \multicolumn{2}{l}{\textbf{Mean}}
% & 4.4 & 0.32 & 4/6 & 3/6
% & 14.2 & 126.3 & 8.91 \\

% \bottomrule
% \end{tabular}
% \end{table*}

\section{Discussion}

Based on prior experience with vision-language-action- as well as world-action-models, the prevailing assumption was that the development of AI for interventional autonomy needed large collections of demonstrations, careful engineering, and long training times before a model could meet the required accuracy. Here, we showed that interventional procedures requiring precise tool manipulation and multi-robot coordination can be performed autonomously in the real world without any of these. Unlike prior approaches that update the model's weights based on demonstrations, our approach lets the model update its harness based on prior experience so that the changes made to its tools and instructions result in improved model's performance. This approach to model improvement is significantly more sample efficient than conventional parameter updates. 

However, this approach -- at least for now -- comes with practical limitations. First, regarding the method, the interventions were slow and associated with high token counts, particularly on the real system, where a run took two hours on average and cost \$35-\$41 in tokens for the injections. The agent also practiced on, and was evaluated on, a small number of simulated roll-outs, with a single round of self-improvement per intervention. The one facet joint injection that failed was in a joint with hypertrophy, which suggests that the simulated cases should include pathological anatomy. This, of course, is a major benefit of development in simulation where the inclusion of edge cases is feasible, but underscores the need to actually do so for robust system performance. Finally, in our implementation, the anatomical targets and the rules that score a placement were defined by hand, and the agent learns to satisfy the rule that scores its trials. This, however, can also be an advantage, since it lets a clinician lead the agent towards a preferred strategy or placement.

Second, and looking down a translational path, bringing such a system into clinical practice raises questions that go beyond the method. Medical devices are authorized on the assumption that the product can be fully described and that it stays as it was when it was evaluated. Our system meets neither assumption. We rely on a proprietary general-purpose large language model as the agent, which does not offer the necessary transparency on its training data or change control. Moreover, a central strength of the system is that it can change and adapt quickly, even after a single trial, because our approach does not retrain the full model but merely adjusts parts of the model harness. Mechanisms such as the predetermined change control plan of the U.S. Food and Drug Administration allow an AI-enabled device to be modified after authorization, but the modifications must be specified in advance and supported by evidence~\cite{fda2024pccp}. Under such a mechanism, every revision of the harness would have to be shown to perform better on a large number of cases. This mechanism is well-intended and is suitable for certain changes and for certain models. It is, however, not well matched to systems like the ones described here that learn not through parameter updates but through a mechanism more akin to how clinicians learn: a clinician is capable of adjusting their mental model from a single instructive case or a mentor's guidance, which our system here is capable of replicating. However, there is no current regulatory mechanism that would allow this improvement to be deployed quickly. Our approach offers two pieces for a possible solution. First, the changes to the model harness are explicit instructions and code that can be reviewed. Second, each revision can be tested on many simulated cases to characterize changes in system performance. Whether such evidence would be accepted, and how the underlying model can be held fixed, remain open questions.

\section{Methods}\label{methods} 

\subsection{AI model ablation}

To select the model driving the agent, we evaluated four general-purpose multimodal models on simulated transpedicular access: Claude Opus 5.5~\cite{anthropic2026opus55}, Claude Fable 5.2~\cite{anthropic2026fable52}, GPT-6 Astra~\cite{openai2026gpt6astra}, and GPT-6.1 Sol~\cite{openai2026gpt61sol}. Every model received the same initial harness and performed one intervention per vertebral level on a different simulated patient: five lumbar levels (L1--L5) and ten thoracic levels (T3--T12), on either side. Each intervention was scored (see `Evaluation metrics') and counted as successful when the needle was inserted and both scores were above zero. We also recorded the number of X-rays, the number of agent turns, the duration, the output tokens, and the cost of each roll-out (Table~\ref{tab:ablation_region}).

Claude Fable 5.2 had the highest success in both regions (10 of 15 interventions overall, against 8, 8, and 2 for the other models) and needed the fewest turns, at a higher cost and duration per intervention. GPT-6 Astra placed its successful lumbar needles accurately but used the most X-rays and lost accuracy in the thoracic spine. GPT-6.1 Sol rarely inserted the needle; its low time and cost reflect interventions that ended early, not efficiency. The thoracic levels, with their narrower pedicles, were harder for every model. We therefore used Claude Fable 5.2 in all other experiments, both as the agent that performs the interventions and as the self-improvement agent.

\begin{table}[!htbp]
\centering
\footnotesize
\setlength{\tabcolsep}{3pt}

\caption{\textbf{Model ablation on simulated transpedicular access across vertebral levels and sides.} Clearance score and tip placement score (Methods) are averaged over the episodes that were completed. The success (inserted, with both scores above 0) is taken over every episode run. Within each region, the best value is in bold and the second best is underlined.}
\label{tab:ablation_region}

\begin{tabular}{@{}ll r rrc rrrrr@{}}
\toprule
 & & & \multicolumn{3}{c}{Accuracy} & \multicolumn{5}{c}{Efficiency} \\
\cmidrule(lr){4-6}\cmidrule(lr){7-11}
Model & Region & $n$ & \makecell{Clearance\\score} & \makecell{Tip\\placement} & Success & X-rays & Turns & \makecell{Time\\(min)} & \makecell{Output\\(k tokens)} & \makecell{Cost\\(\$)} \\
\midrule
\multirow{2}{*}{Opus 5.5} & Lumbar & 5 & 0.38 & 0.42 & \underline{3/5} & \underline{34.6} & 41.0 & 13.7 & 74.3 & \underline{2.94} \\
 & Thoracic & 10 & \textbf{0.61} & \textbf{0.45} & \underline{5/10} & 35.9 & 45.0 & 16.9 & 90.6 & \underline{3.62} \\
\midrule
\multirow{2}{*}{Fable 5.2} & Lumbar & 5 & \underline{0.64} & 0.45 & \textbf{4/5} & \textbf{26.0} & \textbf{16.8} & 20.0 & 94.0 & 5.92 \\
 & Thoracic & 10 & \underline{0.52} & \textbf{0.45} & \textbf{6/10} & \underline{33.4} & \textbf{17.2} & 26.0 & 124.3 & 7.40 \\
\midrule
\multirow{2}{*}{GPT-6 Astra} & Lumbar & 5 & \textbf{0.82} & \underline{0.48} & \underline{3/5} & 57.8 & 37.2 & \underline{10.9} & \underline{20.8} & 4.97 \\
 & Thoracic & 10 & \underline{0.52} & 0.35 & \underline{5/10} & 46.8 & 32.4 & \underline{9.7} & \underline{18.9} & 3.97 \\
\midrule
\multirow{2}{*}{GPT-6.1 Sol} & Lumbar & 5 & 0.43 & \textbf{0.49} & 2/5 & 48.4 & \underline{34.8} & \textbf{8.7} & \textbf{18.8} & \textbf{0.81} \\
 & Thoracic & 8 & -- & -- & 0/8 & \textbf{26.5} & \underline{20.6} & \textbf{5.2} & \textbf{12.0} & \textbf{0.39} \\
\bottomrule
\end{tabular}
\end{table}

\subsection{Automatic label propagation}\label{label_propagation}

Simulated practice and automatic evaluation require each case to carry the anatomical targets of the intervention: the transpedicular path, the articular surfaces of the facet joints, and Kambin's triangle. Annotating them by hand on every CT scan does not scale, so we annotated them once and propagated them automatically.

We built a statistical shape model of the vertebrae from segmented CT scans~\cite{wasserthal2023totalsegmentator}: all vertebral surfaces are brought into point-to-point correspondence, and the model stores their mean shape and its main modes of variation~\cite{inigo2026spinedart}. The targets were defined once on the mean shape. 
% The transpedicular paths and the outlines of the four facet surfaces of a vertebra were drawn on it by hand. Kambin's triangle was constructed from anatomical landmarks of the two adjacent vertebrae, following its clinical definition: its base lies on the superior endplate of the lower vertebra, its height runs along the superior articular process, and its third side follows the course of the exiting nerve root, inferred from the pedicle above.

For a new case, the shape model is fitted to each segmented vertebra by alternating a rigid alignment with an optimization of the shape weights. Because every point of the fitted model corresponds to a point of the mean shape, the annotations are carried to the new vertebra and projected onto its surface. The same procedure labels the simulated cases and the CT scans acquired after the \textit{ex vivo} placements, so both are evaluated against targets defined in the same way.

% \subsection{Deployment on the real system}\label{real_system_doc}

% \chg{For the \textit{ex vivo} experiments, the harness improved in simulation was used unchanged, and one document describing the real system was added to it. The document does not explain how to perform the intervention. It lists what differs from the simulator: an operator may reject or stop a motion or an X-ray exposure, and the agent is told how such a rejection is reported; the imaging system has a restricted range of motion and its position after a move is less repeatable; the needle is flexible, can bend in tissue and stops at bone without any signal; real X-rays contain noise, scatter and metal, and the needle and the joint line are fainter in them than in rendered images; and the vertebra segmentation model can miss or merge vertebrae.}

\subsection{Evaluation metrics}\label{eval_metrics}

Each placement is scored from the final needle pose and the three-dimensional anatomy, with one or two metrics per intervention. The metrics are computed automatically from the vertebral landmarks that identify the pedicles, the facet joints and Kambin's triangle, which are propagated automatically to each case (see `Automatic label propagation'). In simulation, the needle pose is known, and the anatomy comes from the segmented CT scan of the case~\cite{wasserthal2023totalsegmentator}. In the \textit{ex vivo} experiments, the needle is segmented in the CT scan acquired after the placement, which gives its tip and its axis, and the vertebrae are segmented in the same scan~\cite{isensee2025nninteractive}.

\paragraph{Transpedicular access.} We define two metrics, each ranging from 0 to 1, to score a transpedicular needle placement.

The \textit{clearance score} measures how far the cannula stays from the pedicle wall. With $d$ the smallest distance from the needle's axis to the pedicle wall, $r$ the radius of the cannula and $R$ the radius of the largest circle that fits in the narrowest cross-section of the pedicle (the isthmus),
\begin{equation}
s_\mathrm{clearance} =
\begin{cases}
0, & d \le r,\\[2pt]
\dfrac{1}{2} + \dfrac{1}{2}\,\min\!\left(1,\ \dfrac{d - r}{R - r}\right), & d > r.
\end{cases}
\end{equation}
The score is 0 when the cannula touches or breaches the wall, at least 0.5 when it does not, and 1 when the cannula is as far from the wall as the pedicle allows. 

The \textit{tip placement score} compares the tip with a target region in the vertebral body: in depth, from two thirds to five sixths of the body; in width, from the midline to 0.6 of the half-width on the side of the pedicle; and in height, the middle third. The score is 1 at the centre of this region, 0.5 on its boundary and 0 at the wall of the vertebral body, and changes linearly in between. 

A placement fails when the needle is not inserted, when its tip ends outside the vertebra, or when the shaft leaves the bone. Its score is 0 for a failed placement and, otherwise, the mean of the two scores. Clinical guidelines describe a good transpedicular placement qualitatively but do not establish numerical limits, so we set the thresholds of these rules manually, relative to the propagated annotations. In the \textit{ex vivo} experiments, the needle stops at the skin, so both scores are computed on the needle's line extended into the vertebra, with the tip assumed to stop at three quarters of the depth of the vertebral body.

\begin{figure}[!htbp]
    \centering
    \includegraphics[width=1\linewidth]{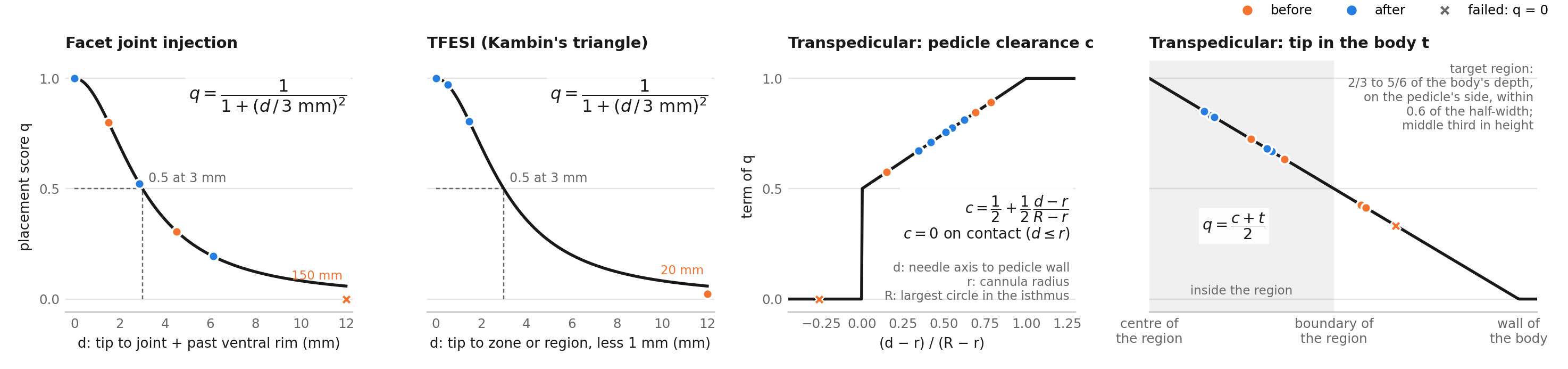}
    \caption{\textbf{Placement score.} A failed placement scores 0. A completed placement scores between 0 and 1 according to the placement measure of the intervention.}
    \label{fig:score_formula}
\end{figure}

\paragraph{Facet joint injection.} The \textit{tip-to-joint distance} is the distance from the needle tip to the joint space. The joint is described by its two articular surfaces, the inferior facet of the upper vertebra and the superior facet of the lower one, and by the surface midway between them. The distance is 0 when the tip lies between the two facets, within the extent of the joint; otherwise it is the distance from the tip to the nearest point of the mid-surface. We define its score in the automatic evaluation as $1/(1+(d/d_0)^2)$, where $d$ is the tip-to-joint distance, and $d_0 = 3$~mm (Fig.~\ref{fig:score_formula}). The score is 1 when the tip lies in the joint, 0.5 when it is 3~mm away, and 0 when the needle was not inserted.

\paragraph{Transforaminal epidural injection.} The \textit{tip-to-triangle distance} is the distance from the needle tip to Kambin's triangle, annotated in the CT scan as a triangle with three vertices. The distance is negative when the needle has passed through the triangle, so that the tip lies beyond it (good), and positive when the needle has not reached it (short). The placement score uses the same equation as in facet joint injection evaluation, where $d$ is the distance by which the tip falls short of the triangle beyond a tolerance of 1~mm. The score is 0 when the needle was not inserted, when its shaft passes more than 1~mm beyond the side of the triangle that borders the exiting nerve, or when the tip lies in the upper half of the foramen (Fig.~\ref{fig:score_formula}).

\backmatter

\bmhead{Data availability}

The data generated in the simulated roll-outs will be made publicly available upon publication. No physical materials were generated in this work.

\bmhead{Code availability}

The code necessary to reproduce the results in this paper will be made publicly available upon publication.

\bmhead{Acknowledgements}

We thank Ali Uneri, Associate Research Professor at Johns Hopkins Medicine, for providing the needles in the \textit{ex vivo} study and for his advice on the experiments.

\bmhead{Funding}

This work was funded in part by NIH R01 EB036341 and Johns Hopkins Internal Funds.

\bmhead{Author contributions}

B.I. conceived and implemented the system, carried out the experiments, and wrote the manuscript. M.S. carried out experiments and contributed to system design and writing the manuscript. Z.M. contributed to the implementations and carried out experiments. S.B. and A.J. provided the clinical background and performed the clinical evaluation of the needle placements. A.K. provided mentorship and contributed to writing the manuscript. M.U. supervised the project and contributed to the conception of the study and to writing the manuscript. All authors reviewed and approved the final manuscript.

\bmhead{Competing interests}

The authors declare no competing interests.

%%===========================================================================================%%
%% If you are submitting to one of the Nature Portfolio journals, using the eJP submission   %%
%% system, please include the references within the manuscript file itself. You may do this  %%
%% by copying the reference list from your .bbl file, paste it into the main manuscript .tex %%
%% file, and delete the associated \verb+\bibliography+ commands.                            %%
%%===========================================================================================%%

\bibliography{sn-bibliography}% common bib file
%% if required, the content of .bbl file can be included here once bbl is generated
%%\input sn-article.bbl

\end{document}